\documentclass{article}
\usepackage{microtype}
\usepackage{graphicx}
\usepackage{booktabs,tabularx}
\newcolumntype{Y}{>{\centering\arraybackslash}X}
\newcolumntype{P}[1]{>{\raggedright\arraybackslash}p{#1}}
\newcommand{\paperTable}[2]{%
  \small\centering
  \setlength{\tabcolsep}{#1pt}%
  \renewcommand{\arraystretch}{#2}%
}
\newcommand{\interval}[1]{\mbox{\footnotesize[#1]}}
\newcommand{\noentry}{\textemdash}
\usepackage[hyperfootnotes=false]{hyperref}

\usepackage[preprint]{icml2027}
\usepackage{amsmath,amssymb,amsthm}
\usepackage{placeins}
\newtheorem{proposition}{Proposition}
\newcommand{\norm}[1]{\lVert #1\rVert}
\icmltitlerunning{Do World Models Simulate Time Internally?}

\definecolor{paperblue}{HTML}{006AA6}
\hypersetup{pdfsubject={Preprint},citecolor=paperblue,linkcolor=paperblue,urlcolor=paperblue}
\begin{document}
\twocolumn[
  \icmltitle{Do World Models Simulate Time Internally?}
  \begin{icmlauthorlist}
    \icmlauthor{Mark Obozov}{innopolis}
  \end{icmlauthorlist}
  \icmlaffiliation{innopolis}{Innopolis AI Center}
  \icmlcorrespondingauthor{Mark Obozov}{m.obozov@innopolis.ru}
  \icmlkeywords{Looped transformers, world models, activation patching, conditional prediction}
  \vskip 0.3in
]
\printAffiliationsAndNotice{}

\begin{abstract}
A world model can predict the outcome of an entire plan in one call. Does it simulate the plan step by step? In transformers trained to predict the final orientation of a rotating object, we find evidence for temporal order but can rule out a simple form of simulation. If each layer passed on just the orientation at a particular step, two routes through that orientation at that step would be interchangeable. We test this by copying the activation at that layer from one run into another. Early layers best predict the effects of early changes of plan, and later layers work better for later changes. Yet two routes that agree at the start, at the best matching step and at the end can still give different predictions after the exchange. Even choosing the step separately for each plan and layer leaves about a third of the sensitivity to changes of route unexplained when the destination is fixed.
\end{abstract}

\section{Introduction}

Suppose we give a robot ten commands, then decide to change the last five. With a simulator, we can save the robot's position and velocity at step five and try as many continuations as we like. Can we do the same with a world model?

Several recent models predict a representation of the final image from the initial image and the entire plan in a single call~\citep{gao2026,ren2026,fastjepa2026}. We never have to tell them where the robot should be halfway through. It is tempting to think that somewhere in the middle of the network the model has worked this out for itself.

\begin{figure*}[t]
\centering
\includegraphics[width=\textwidth]{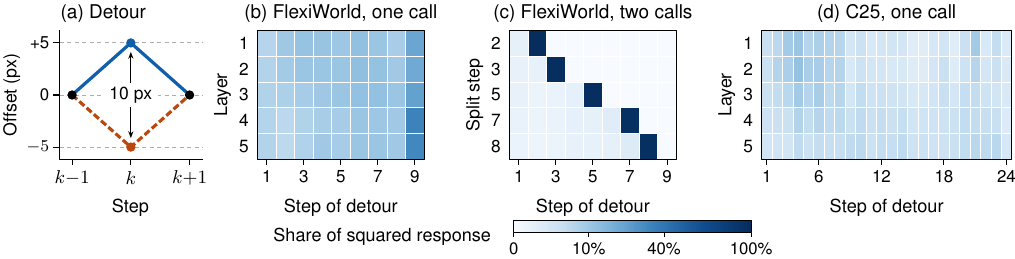}
\caption{\textbf{Which step affects the prediction?} (a) The two routes differ only at step $k$. Each column in (b) to (d) moves this difference to a new step. Each row fixes where we copy the state. When we split the plan between calls to FlexiWorld (c), the largest effect identifies the split. Inside one call to FlexiWorld (b) or C25 (d), several steps affect each layer. Color gives each step's share of the squared response in its row on a square root scale.}
\label{fig:pulse}
\end{figure*}

\textbf{A test with two routes.} Consider a robot that comes to rest after each move. On one route, moves five and six are a step right and a step left. On the other, they come in the opposite order. Everything else is identical. The positions differ only after move five (Figure~\ref{fig:pulse}a).

Now give the robot the same new commands on both routes. If the switch comes after move five, the two final positions can differ. If it comes after move six, they must agree. By looking at the final positions alone we can therefore test whether a saved state still carries information about the detour.

In a network we can save an activation after a layer, but we do not know which move, if any, it corresponds to. We run both routes up to that layer. We then run the network twice on a third plan, inserting the saved activation from a different route each time. The remaining layers see the same third plan in both runs. If the predictions differ, the difference must have come through the saved activation.

\textbf{Our answer.} Some models follow the order of events, but a single physical state does not explain what passes from layer to layer. In transformers trained to predict the final orientation of an object, we can match early layers to early rotations and later layers to later rotations. The times learned from rotations even help predict changes of course for a robot moving in a plane. Yet even if we hold the orientation fixed at the best matching step, a change of route can still affect the prediction.

Can a planner reuse the saved activation? In rotation models with separate weights at each layer, running the revised plans from scratch reduces squared error by $86\%$ relative to predicting no effect of the change. Reusing the layer assigned to the turn does worse than predicting no effect at all.

\section{Can We Locate a Single Physical Step?}\label{sec:pulse}

\subsection{What information passes through a layer?}

We call the run that supplies the activation the \emph{donor} $D$ and the run that receives it the \emph{recipient} $R$. We stop both at the same point $p$ in the network, replace the recipient's state with the donor's, and finish the computation on the recipient's plan. Let $Y_p(D,R)$ be the resulting prediction.

The donor's commands $u$ trace a physical path $X_0,\ldots,X_H$. We will call an intermediate state $X_k$ a \emph{waypoint}. The step $k$ counts actions in the world, whereas the cut $p$ counts blocks in the network. If the donor influences the prediction only through its start, its destination and a waypoint at step $k_p$, then for a given context $C$ (scene and execution order),
\begin{equation}
  Y_p(D,R)=f_p(X_0,X_H,X_{k_p},R,C).
  \label{eq:factor}
\end{equation}
We include the destination because predicting it is the training objective. Even a layer that already knows the answer may still carry information about the route. Equation~\eqref{eq:factor} asks whether one waypoint accounts for all of that additional information the recipient uses. The function $f_p$ can be arbitrary. Whether the prediction is physically correct is a separate question.

\subsection{Changing the position at just one step}

In TwoRoom no velocity carries over between moves. We swap two opposite horizontal moves and leave all vertical moves unchanged. Near a wall the return move may fail to undo the first, so we check every position and retain only paths that differ at the intended step $k$ alone.

For each pair of such donors $D,D'$ we use the same recipient $R$. The mean squared change in its prediction is
\begin{equation}
 E_{pk}=\mathbb E_k\norm{Y_p(D,R)-Y_p(D',R)}^2.
 \label{eq:pulse}
\end{equation}
Read across a row of Figure~\ref{fig:pulse}. The layer stays fixed while the detour moves along the path. If that layer always uses step $k_p$, a detour anywhere else leaves every argument of $f_p$ unchanged. Only column $k_p$ can be nonzero. For example, if a layer passes on the position after move five, swapping moves five and six can change the answer, but swapping moves three and four cannot. A single peak would still leave open the possibility that changing several steps together matters.

\begin{table}[t]
\centering
\caption{\textbf{How much of the response falls at one step?} For Peak we divide the largest entry in each row of $E$ by the row sum, then average over rows. Scale compares the mean squared effect of a detour with that of replacing the entire donor plan. Intervals for Peak use independent contexts.}
\label{tab:pulse}
\paperTable{1.85}{1.17}
\begin{tabularx}{\linewidth}{@{}l*{3}{Y}@{}}
\toprule
Exchanged state & Peak (\%) & 95\% CI & Scale (\%)\\
\midrule
FlexiWorld, layer & 25.57 & \interval{24.46, 26.93} & 0.139\\
FlexiWorld, split & \textbf{98.00} & \interval{97.86, 98.15} & 11.205\\
C25, layer & 8.71 & \interval{8.29, 9.29} & 0.093\\
\bottomrule
\end{tabularx}
\end{table}

\paragraph{A check with a known answer.}
We first split a plan into two calls to FlexiWorld~\citep{ren2026}. The first call predicts the state after $h$ donor commands. At a split after move five, for instance, the first call sees just those five commands. The second starts from this prediction and executes the remaining recipient commands. Here we know the step at which the two plans meet.

Figure~\ref{fig:pulse}c shows the result. A detour after the split cannot affect the first call, which has yet to see those commands. The informative part of the plot lies to the \emph{left} of the peak. The first call sees every earlier move, yet almost the entire response falls at the split. This holds across all nine possible splits (Table~\ref{tab:visualscale}).

\paragraph{Inside a single call.}
We now give the same network all ten commands at once. At each of five internal cuts we copy the residual stream. The remaining blocks read the recipient's commands. For comparison we use five evenly spaced splits rounded to whole steps. Both experiments cover all 116,224 eligible swaps. For a second predictor, C25~\citep{c25release}, we sample longer paths and copy the three history tokens together (Appendix~\ref{app:visual}).

In Figure~\ref{fig:pulse}b and d, the largest entry accounts for about a quarter of a row in FlexiWorld and less than a tenth in C25 (Table~\ref{tab:pulse}). This rules out one fixed step per layer in~\eqref{eq:factor}. The absolute changes are small, however. Even without an exchange both models give slightly different predictions for routes that end together.

\section{Matching Layers to Physical Steps}\label{sec:order}

Several steps can influence a layer even if some steps matter more than others. Does the most informative step get later as we go deeper into the network? We first assign a step to each layer. We then test the assignment by predicting what happens when the plan changes.

\subsection{Fitting the times on ordinary plans}

Section~\ref{sec:pulse} varied the robot's position after move five while holding the rest of its route fixed. Now reverse the experiment. Keep the start, the position after move five and the destination fixed. Vary the route between them. If step five explains what a layer passes to the recipient, these changes should have little effect on its prediction.

For any candidate step $k$ write $Z_k=(X_0,X_H,X_k,R,C)$. Let $S_p(k)$ be the mean squared error of the best forecast of $Y_p$ from $Z_k$. We can measure this error without training a second network. Draw two donors $D,D'_k$ independently conditional on $Z_k$. For outputs with finite second moments,

\begin{align}
 S_p(k)&=\inf_g \mathbb E\norm{Y_p-g(Z_k)}^2\nonumber\\
 &=\tfrac12\mathbb E\norm{Y_p(D,R)-Y_p(D'_k,R)}^2.
 \label{eq:replica}
\end{align}
Both predictions have the same conditional mean, which minimizes the error in the first line. Subtract it from each. The two residuals are conditionally independent with mean zero, so their squared difference has twice the expected squared norm of either residual. Appendix~\ref{app:models} describes how we draw the two paths.

A small $S_p(k)$ favors assigning step $k$ to layer $p$. For the networks below we assign a time $s_p$ to each of five cuts. We fit the times jointly on calibration paths by minimizing $\sum_p S_p(s_p)$ subject to $0\leq s_1\leq\cdots\leq s_5\leq H$ using dynamic programming. We call the result a \emph{schedule}. We also fit a single time shared by all layers and try even spacing, $s^0=(2,4,6,8,10)$ for $H=12$.

\subsection{Testing the times on new plans}

The fitted times are in order by construction. What would give that order physical meaning? If we assign layer three to step five, its activation should help predict the effect of changing course after step five.

We call such a change a \emph{turn}. On trial $i$ the two donors start and end together as before, but can now differ at step $k$. In the physical system we execute the first $k$ actions of each donor followed by the same remaining actions from the recipient. Let $t_{ik}$ be the difference between the two final states in the model's target coordinates. In the network we exchange activations at layer $p$ instead. The difference between the two predictions is $y_{ip}$.

We can compare $y_{ip}$ with $t_{i,s_p}$ and then shuffle the assigned steps across layers. This tests whether the assignment helps on those particular turns. It gives different schedules different test cases, and some turns are easier than others.

For a fair comparison we score every schedule on \emph{all} interior steps $k=1,\ldots,K$, where $K=H-1$. Each turn uses the layer whose assigned time is closest to $k$. For a tie we average the losses, giving equal weights $W_{pk}$ to the nearest layers and zero to all others. Our skill score is

\begin{equation}
 A(W)=1-\frac{\sum_{i,k,p} W_{pk}\norm{y_{ip}-t_{ik}}^2}
                   {\sum_{i,k}\norm{t_{ik}}^2}.
 \label{eq:grid}
\end{equation}
Predicting no difference gives $A=0$. Negative skill means that using the exchanged state does worse. Even $A=1$ leaves room for a bias common to both predictions.

A model may get the direction right and the size wrong. We measure direction by averaging the cosines across trials,
\begin{equation}
 C(W)=\frac{1}{nK}\sum_{i,k,p}W_{pk}
       \langle\widehat y_{ip},\widehat t_{ik}\rangle,
 \qquad \widehat v=v/\norm v .
 \label{eq:cos}
\end{equation}
where $n$ counts trials and $\widehat 0=0$. Concatenating trials before normalization can give a cosine near zero even with perfect alignment on every trial, if predictions are large on odd trials and targets on even ones.

A schedule can also benefit from using a good layer more often. To measure the gain from using it at the right time, we keep its frequency fixed and spread its weight evenly across turns, $\bar W_{pk}=K^{-1}\sum_j W_{pj}$. The squared norms cancel, leaving
\begin{equation}
 A(W)-A(\bar W)=
 \frac{2\sum_{i,k,p}(W_{pk}-\bar W_{pk})\langle y_{ip},t_{ik}\rangle}
      {\sum_{i,k}\norm{t_{ik}}^2}.
 \label{eq:allocation}
\end{equation}

\begin{figure*}[t]
\centering
\includegraphics[width=\textwidth]{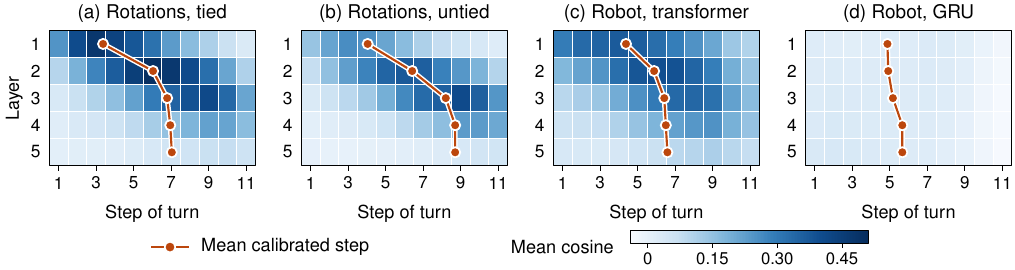}
\caption{\textbf{Early layers predict early turns best.} Darker cells indicate closer agreement in direction between the predicted and actual change in destination. We average the cosine over trials. The orange dots show the mean step assigned to each layer in a separate experiment with no turns. In the new rotation transformers (a, b) and the robot transformer (c), the strongest agreement shifts toward later turns with depth. The robot GRU (d) shows little agreement at any step.}
\label{fig:order}
\end{figure*}

\section{Does Timing Transfer Across Systems?}\label{sec:transfer}

\subsection{Repeating the experiment with new models}

We chose rotations after exploring several tasks because their order generally matters. The model sees three views of an object, twelve rotation commands and a binary cue specifying whether to follow a hidden order of the command slots or its reverse. It predicts only the final views. A frozen autoencoder maps both sets of views to image codes. The waypoint here is the object's orientation after $k$ rotations.

All six transformer blocks read the entire plan. Only the state token passes between blocks. We copy this token after each of the first five blocks. A tied transformer repeats the same block. Its untied partner starts with identical copies trained separately on the same minibatches. We also train a residual network on the flattened plan for each sharing scheme (Table~\ref{tab:settings}).

We call each set of four models with a shared encoder a \emph{training index}. It counts as one replicate. After twelve discovery indices we trained twelve more with fresh encoders, execution orders, data, initializations and optimization streams. We include every run.

For each model and cue we use 256 plans for calibration in~\eqref{eq:replica} and 512 for evaluation. We draw independent samples of the same sizes for turns. We average ratios over the two cues within a run, then resample runs for the intervals.

An internal note specified the first ten comparisons in Table~\ref{tab:tests} before replication. We had no external registration. Under sign symmetry we enumerate all sign flips to compute both tails of the paired test and apply Holm's correction to these ten comparisons.

\subsection{Which predictions improve?}

\paragraph{Forecasting the exchange.}
The start and destination explain about three quarters of the variation across donors (Table~\ref{tab:forecasts}). Observing the object at one step common to all layers explains about half the remainder. Allowing later layers to use later steps improves the fit in both groups. Even in the untied models, where the gain is larger, it amounts to less than three percentage points of the total variation.

\begin{table*}[t]
\centering
\caption{\textbf{The choice of turns can reverse the ranking of schedules.} The first two columns give each schedule's skill minus its mean skill after shuffling its own five turns, in percentage points (pp). On the same eleven turns, we compare skill $A$ and mean cosine $C$ directly. Intervals are marginal. Bold marks the highest inferred skill within each group. Transfer applies the schedule from tied rotation transformers to the robot transformer. The other robot rows use times fitted on robot paths.}
\label{tab:grid}
\paperTable{1.5}{1.15}
\begin{tabularx}{\linewidth}{@{}l*{8}{Y}@{}}
\toprule
& \multicolumn{2}{c}{Gain on own turns (pp)} & \multicolumn{2}{c}{Skill on all turns (\%)} & \multicolumn{4}{c}{Inferred minus even on all turns}\\
\cmidrule(lr){2-3}\cmidrule(lr){4-5}\cmidrule(l){6-9}
Predictor & Inferred & Even & Inferred & Even & $\Delta A$ (pp) & 95\% CI & $100\,\Delta C$ & 95\% CI\\
\midrule
Discovery, tied & 13.81 & 10.62 & \textbf{11.39} & 2.05 & 9.34 & \interval{5.89, 13.44} & 6.23 & \interval{3.92, 8.85}\\
Discovery, untied & 14.62 & 8.82 & $-8.94$ & $-13.95$ & 5.01 & \interval{1.90, 8.88} & 5.10 & \interval{3.46, 7.01}\\
\midrule
New, tied & 8.36 & 7.98 & \textbf{5.00} & $-1.92$ & 6.92 & \interval{3.47, 10.58} & 5.22 & \interval{2.75, 7.84}\\
New, untied & 13.85 & 6.95 & $-15.04$ & $-16.74$ & 1.71 & \interval{$-2.44$, 5.45} & 5.46 & \interval{4.29, 6.70}\\
\midrule
Robot transformer & 1.77 & 4.41 & 13.21 & 11.69 & 1.52 & \interval{0.58, 2.58} & 2.30 & \interval{1.19, 3.48}\\
Robot GRU & $-0.03$ & $-0.17$ & $-1.42$ & $-1.50$ & 0.09 & \interval{0.02, 0.16} & 0.21 & \interval{0.01, 0.43}\\
Robot, transfer & \noentry & \noentry & \textbf{14.35} & 11.69 & 2.65 & \interval{1.69, 3.65} & 2.24 & \interval{1.50, 2.91}\\
\bottomrule
\end{tabularx}
\end{table*}

\paragraph{Predicting a turn.}
In Figure~\ref{fig:order}a, the first layer is most accurate in direction for turns after step three. The third layer peaks at step nine. The orange dots show the times fitted without any turns. They follow the same trend, though they need not coincide with the darkest cells. At every new rotation index, with or without weight sharing, shuffling the inferred times costs us both skill and direction. Shuffling evenly spaced times hurts both scores too. For the robot transformer, even spacing gains more over a shuffle but loses to inferred timing on common turns (Table~\ref{tab:grid}).

On the common turns, inferred timing improves direction in both groups. Only the tied models show clear evidence of a gain in skill (Table~\ref{tab:tests}). The untied models actually have negative skill. Are the turns too hard for them? If we give them the revised plans from the start, skill rises from $-15.04\%$ to $86.04\%$ on the same pairs (Table~\ref{tab:reruns}).

Accounting for how often we use each layer as in~\eqref{eq:allocation} still favors inferred over even timing in both groups. There is little sign of a corresponding shift in direction among residual controls (Table~\ref{tab:turns}).

\paragraph{Does each model need its own schedule?}
For each sharing scheme we averaged the fitted times across discovery runs and applied this schedule to all the new networks. Refitting gave much the same skill, with both intervals for the difference covering zero. With examples of turns for calibration, we did better by choosing the layer with the smallest physical error for each turn (Table~\ref{tab:turns}). The layer whose response is easiest to predict from a waypoint need not make the best prediction from there.

\subsection{From rotating objects to a moving robot}

We take the mean schedule from the tied rotation transformers in discovery and apply it unchanged to a different system. At each step a robot turns and moves a signed distance. We predict its final position and heading. The twelve existing pairs of transformers and gated recurrent units (GRUs) have the same number of commands and passes as in the rotation task. Each pair uses its own random order of command slots and its reverse. Every pass sees the full plan.

We chose this comparison after looking at local sensitivities and before scoring robot turns. For exact sampling on fresh trials the two donors agree on four steering angles (Appendix~\ref{app:models}). No robot trajectory enters the estimate of the times.

The rotation schedule improves skill over even spacing in all twelve robot transformers. Both skill and direction gains survive correction for the three robot tests. The GRU is more accurate on ordinary calls, yet gains only 0.16 percentage points in skill and loses 0.0011 in mean cosine.

With turns available for calibration we can skip time estimation altogether. In a secondary analysis we chose the layer with the least mean normalized loss for each turn on rotations and used it for that turn on the robot. This gave our best transfer result, $17.76\%$ skill (Table~\ref{tab:lookup}).

\section{Can One Waypoint Explain a Layer?}\label{sec:local}

A layer might represent step four on one plan and step six on another. A schedule shared by all plans would blur that distinction. We now let the layer use whichever step fits each plan best.

\subsection{A test that allows the step to vary}

On a single plan even a constant function can match the prediction. Instead we test how the prediction changes as we perturb the commands. Imagine changing a sequence of rotations without changing the orientation at step five or at the end. If these two orientations and the start suffice to explain what the recipient uses, it must be insensitive to this change.

We start the donor and recipient on \emph{identical} inputs. We vary only the donor commands $u\in\mathbb R^m$, so the perturbation reaches the output only through the state we copy. With the start and context fixed, let

\begin{align}
 G&=\partial_u X_H, & P&=I-G^\dagger G,\nonumber\\
 B_k&=(\partial_u X_k)P, & J_p&=(\partial_u Y_p)P.
 \label{eq:tangent}
\end{align}
Here $G^\dagger$ denotes the pseudoinverse of $G$. The projection $P$ keeps only changes that preserve the destination to first order. For a perturbation $v$, $B_kv$ is the resulting change in the waypoint and $J_pv$ the change in the prediction, both to first order. We ask how much of $J_p$ we can predict from $B_k$, weighting directions equally in command coordinates.

\begin{proposition}[Best waypoint for a given input]\label{prop:local}
Write $\Lambda$ for the derivative of the readout with respect to the waypoint. The least squared error in predicting $J_p$ is
\begin{align}
 e_p&=\min_{k,\Lambda}\norm{J_p-\Lambda B_k}_F^2\nonumber\\
    &=\min_k\norm{J_p(I-B_k^\dagger B_k)}_F^2.
 \label{eq:oracle}
\end{align}
At this input an affine readout suffices to attain the minimum. Further, let a differentiable response agree throughout a neighborhood, point by point, with a member of a finite set of differentiable readouts of the form~\eqref{eq:factor}. Then $e_p=0$, regardless of how the choice varies from point to point.
\end{proposition}
\begin{table*}[t]
\centering
\caption{\textbf{One waypoint misses about a third of the route sensitivity in rotation transformers.} We average over twelve training indices. Fixing the destination retains $F$ of total sensitivity. One waypoint misses $L$ of that remainder, or $FL$ of the total. Adjacent uses neighboring states, Clock adds a scalar and Free allows any map of rank at most three (two for the pendulum). Below, Fixed uses one time across layers and Pair uses two per layer. Each gain compares a schedule with a fixed time fitted on the same plans. Shared schedules use separate calibration plans. Section~\ref{sec:error} explains the error term.}
\label{tab:rank}
\paperTable{2.6}{1.14}
\begin{tabularx}{\linewidth}{@{}P{94pt}*{7}{Y}@{}}
\toprule
& & \multicolumn{5}{c}{Missed at a fixed destination (\%)} & \\
\cmidrule(lr){3-7}
Model & $F$ (\%) & $L$ & 95\% CI & Adjacent & Clock & Free & $FL$ (\%)\\
\midrule
New rotations, tied & 19.48 & 36.59 & \interval{35.35, 37.71} & 27.66 & 7.61 & 0.72 & 7.12\\
New rotations, untied & 16.10 & 32.77 & \interval{29.32, 36.42} & 24.43 & 5.75 & 0.37 & 5.10\\
\addlinespace[2.4pt]
Planar robot, attention & 2.89 & 37.47 & \interval{34.09, 40.72} & 30.36 & 8.40 & 0.46 & 1.00\\
Planar robot, GRU & 0.98 & 54.11 & \interval{52.90, 55.39} & 45.45 & 14.72 & 2.64 & 0.53\\
\addlinespace[2.4pt]
Pendulum, attention & 1.55 & 25.38 & \interval{23.66, 27.21} & 18.41 & 1.20 & 0.48 & 0.39\\
\midrule
& \multicolumn{2}{c}{Missed (\%)} & \multicolumn{2}{c}{Gain per plan (pp)} & \multicolumn{3}{c}{Shared ordered gain (pp)}\\
\cmidrule(lr){2-3}\cmidrule(lr){4-5}\cmidrule(l){6-8}
New rotations & Fixed & Pair & Ordered & Any order & Original & With error & 95\% CI\\
\midrule
Tied & 40.79 & 10.75 & 3.47 & 4.20 & 2.65 & 4.33 & \interval{3.00, 6.00}\\
Untied & 41.54 & 9.60 & 7.44 & 8.77 & 6.82 & 8.66 & \interval{6.77, 10.55}\\
\bottomrule
\end{tabularx}
\end{table*}

\begin{proof}
For fixed $k$ the chain rule leaves just $\Lambda B_k$ after projection, since $P$ removes the term through $X_H$. The best fit therefore projects each row of $J_p$ onto the row space of $B_k$, giving $\Lambda=J_pB_k^\dagger$. Choose the $k$ with the smallest residual and set the affine intercept to match the value at $u$.

What if the readout changes as we move away from $u$? In each direction $v$ some member of the finite set agrees with the response at $u+tv$ along a sequence $t\downarrow0$. Continuity gives agreement at $u$. Taking difference quotients along that sequence gives agreement of the derivatives along $v$. For each candidate the directions of agreement form a linear subspace. Together these cover $\mathbb R^m$. A finite union of proper subspaces has measure zero, so some candidate agrees in every direction.
\end{proof}

Here a readout is a function that predicts the exchanged output from the inputs in~\eqref{eq:factor}. A positive $e_p$ rules out an exact local explanation by any finite set of such waypoint readouts, even if the model switches between them. We call the fit an \emph{oracle} because it sees the derivative it has to predict. It chooses a step and a matrix for each input and layer. Only the output coordinates have to share a step.

\paragraph{How much fits in three numbers?}
An orientation has three degrees of freedom. How well would three freely chosen numbers do? We fit $J_p$ by an arbitrary map of rank at most $d$, the intrinsic dimension of the physical state. The minimum error is the sum of squared singular values beyond the first $d$.

\paragraph{Partway through a rotation.}
Suppose the object has started the next rotation. Its orientation lies on the unique shortest arc joining two consecutive orientations. We give the observer both ends of the arc and a scalar clock indicating how far along it the object has gone. Stacking the projected orientation derivatives in $B$ leaves a residual $M=J_p(I-B^\dagger B)$. The clock derivative adds at most one direction to the row space of $B$. Choosing a leading right singular vector of $M$ leaves squared error
\begin{equation}
 \norm M_F^2-\sigma_1(M)^2 .
 \label{eq:clock}
\end{equation}
We minimize over adjacent steps. This allows, in particular, any smooth choice of time within an interval that stays fixed locally.

\begin{figure*}[t]
\centering
\includegraphics[width=\textwidth]{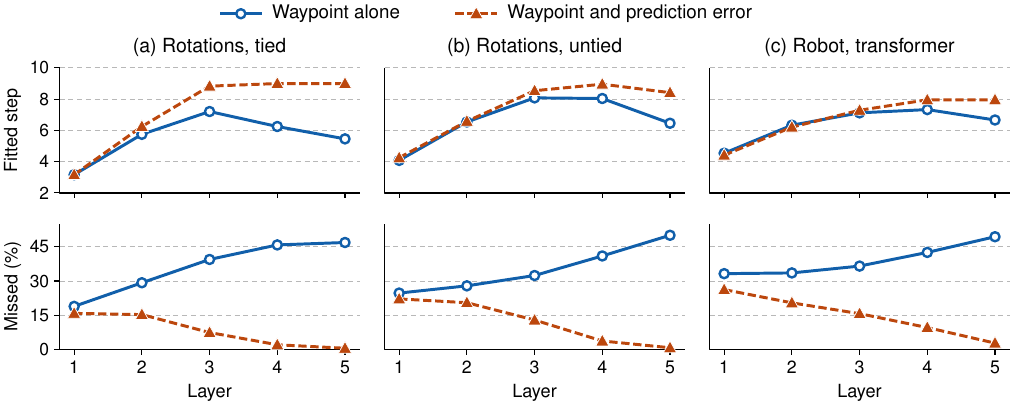}
\caption{\textbf{Ordinary prediction error accounts for much of the late response.} The top row shows the mean step fitted independently at each layer on calibration plans. The bottom row shows how much sensitivity the best waypoint misses on test plans with the destination held fixed. Adding a multiple of the derivative of prediction error (triangles) largely removes the backward shift in fitted time and reduces the unexplained share at later layers. This comparison uses the model's full prediction, which a planner at the cut would still have to compute.}
\label{fig:local}
\end{figure*}

\subsection{How much does a waypoint miss?}

For each cue and training index we draw 256 plans and use half to fit shared times. On the rest we pool squared sensitivities over plans $i$ and cuts $p$,
\begin{equation}
 L=\frac{\sum_{i,p} e_{ip}}{\sum_{i,p}\norm{J_{ip}}_F^2}
 \quad\text{and}\quad
 F=\frac{\sum_{i,p}\norm{J_{ip}}_F^2}
          {\sum_{i,p}\norm{\partial_u Y_{ip}}_F^2}.
 \label{eq:scale}
\end{equation}
Fixing the destination leaves a fraction $F$ of the original sensitivity. Of this remainder the best waypoint misses a fraction $L$. To express the miss relative to the total we average $FL$ over cues and runs (Table~\ref{tab:rank}).

In the new rotation transformers, three freely chosen coordinates explain over 99\% of the sensitivity that remains. The best orientation at a discrete step leaves about a third unexplained. The restriction to a physical state matters more than the number of coordinates. Two adjacent orientations and a scalar clock reduce the miss to about 6 to 8\%. We give the readout more information here than it would get from a single interpolated orientation.

Letting the time vary across layers improves on a common time both when we choose freely on each test plan and when we fit an ordered schedule on independent plans. Both gains survive correction in both groups (Table~\ref{tab:tests}, adjusted $p\leq0.002$).

In the robot transformer $L$ is similar, but the miss is only one percent of \emph{total} sensitivity. A large $L$ alone says little about order. For a pendulum driven by twelve torques, a waypoint comprising angle and angular velocity misses a quarter of the remainder, yet the calibrated moving schedule does slightly worse than a fixed time (Table~\ref{tab:waypointchoices}).

\subsection{Two routes through the same waypoint}

The derivative also tells us how to construct two actual routes through the same waypoint. At the step chosen by the oracle, a leading right singular vector of the residual in~\eqref{eq:oracle} maximizes the linear response while preserving the waypoint and destination to first order. We take a finite step in each direction, then repair the small discrepancies by matching the product of rotations on either side of the waypoint separately.

We use the same initial step size for each test trip, cue and cut in the new rotation transformers, reducing it only if a command falls outside its range or the correction fails (Table~\ref{tab:finitecheck}). Both trips match the original orientation at the chosen step and at the end to within $2\times10^{-13}$ per quaternion coordinate.

In all 30,720 comparisons the same recipient gives answers more than $5\times10^{-5}$ apart in code norm. The linear approximation predicts these differences with relative squared error below $10^{-6}$ in both groups.

These are deliberately chosen examples, many from the same network. Their count tells us little about a random detour. The best time may itself change over a finite step, which is why we rely on Proposition~\ref{prop:local} for the argument about switching.

\section{What Can the Tests Identify?}\label{sec:limits}

\subsection{Does prediction error distort the clock?}\label{sec:error}

If we fit each layer independently, the best matching step in tied rotation models gets earlier between layers three and five (Figure~\ref{fig:local}a, top). Over those same layers the waypoint explains less of the response (bottom). Why would the estimate move backwards?

Near the output, the state may already contain the model's estimate of the destination, including its errors. Two routes to the same destination should give identical predictions without an exchange. Any difference between them is prediction error. Its derivative is $O=(\partial_u\widehat Y)P$, where $\widehat Y$ is the ordinary prediction. Unlike $J_p$, $O$ includes reads of the plan after the cut.

As an exploratory check we fit $J_p-\alpha O$ in~\eqref{eq:oracle}. We fit one coefficient per layer jointly with the times on calibration plans, then freeze both. Most of the reversal disappears (Figure~\ref{fig:local}a and Table~\ref{tab:shift}). A moving schedule still improves on a fixed time in both rotation groups (Table~\ref{tab:rank}). For the robot it gains 2.18 percentage points in the transformer and 0.04 in the GRU.

When the oracle fits both time and coefficient on each test plan, the last layer misses less than one percent in both rotation groups. To obtain $O$ we have to run the model to completion. This fit cannot tell us how the model computed it. With a full matrix of coefficients, the number of available directions alone can permit a perfect fit (Table~\ref{tab:errorsign}).

\subsection{Recovering known times in Push-T}

LeWorldModel (LeWM)~\citep{maes2026} predicts a new code every five commands in Push-T~\citep{chi2023}. This gives us a known answer. We hold the pusher's final position and velocity fixed and fit the response to exchanging the latest code, allowing every intermediate step. For Fast-LeWM~\citep{gao2026} we exchange states inside transition blocks. We calibrate on 64 scenes and test on as many more (Appendix~\ref{app:visual}).

Without the error term we recover all four multiples of five in LeWM. Fast-LeWM selects step 21 everywhere, with or without that term. Here fixing the destination leaves less than one percent of total sensitivity and a waypoint misses over half the remainder (Table~\ref{tab:pushtiming}). The releases also differ in encoders, training objectives and access to commands.

\subsection{Does a correct time imply serial simulation?}

No. We can multiply the first $k$ rotations without ever specifying the initial orientation. Write $U_D$ for the composition of these donor transitions and $V_R$ for the remaining recipient transitions. A serial simulator started at $x$ passes on $U_D(x)$. A tree can form both maps in parallel and pass on $U_D$ itself. Either way we get precisely $V_R(U_D(x))$ for every common $x$, an equality that survives any final encoder and differentiation wherever defined.

On rotations we recover all five times for both algorithms. Averaging the continuations from steps two and ten gives a known mixture. One waypoint misses over a third of the sensitivity and the pair misses essentially none. Appendix~\ref{app:local} shows why even the distinction between past and future can be ambiguous.

\section{Related Work}

\paragraph{What does a world model use?}
A probe can tell us at what depth a physical variable becomes readable~\citep{joseph2026}. Does the network use it~\citep{wang2026}? Even input actions can have little influence on an accurate predictor~\citep{subramanian2026}. Related tests compare histories for consistency~\citep{vafa2024}. In a recursive predictor~\citep{assran2025,maes2026} or a repeated block~\citep{lu2026} we can let the next pass do the reading.

\paragraph{Tracking discrete states.}
In Othello, changing the decoded board can change the next move~\citep{li2023othello}. Inferring how the model arrived at that board poses a further difficulty, since transformers can compose automaton transitions in parallel~\citep{liu2023automata}. For permutation composition \citet{li2025tracking} distinguish a parallel scan from a parity shortcut using probes and prefix interventions. Our states vary continuously and even the step to associate with a given layer is unknown.

\paragraph{Testing a computation.}
In an interchange intervention~\citep{geiger2023} much depends on the choice of coordinates~\citep{geiger2024das,makelov2024illusion}. We fix these and vary how the donor gets to the turn, drawing on conditional sampling~\citep{jansen1999,grandjacques2016} and causal scrubbing~\citep{chan2022}. Besides locating influential directions~\citep{zahm2018} or estimating an intervention~\citep{kramar2024}, a derivative here bounds the performance of any waypoint readout.

\section{Conclusion}

\textbf{Do world models simulate time internally?} If this means that each layer passes on only the physical state at a particular step, our answer for the rotation transformers is no. Even when the two routes agree at the step that best explains the layer, the recipient can tell them apart.

What the layers do preserve is a useful ordering. In the rotation and robot transformers, the layer that best predicts the direction of an early turn tends to precede the best layer for a later turn. The parallel construction in Section~\ref{sec:limits} shows why even perfect timing would be insufficient evidence of serial simulation.

For the robot in the introduction, finding a layer that responds to move five is only a first test. Before reusing it, a planner should compare two ways of predicting the effect of changing the last five moves. Resume from the saved activation, then run the revised plan from the start. Comparing both errors against the physical outcome measures the cost of reuse.

\paragraph{Limitations.}
A model may simulate a trajectory alongside other computations. Even an exact position could be misinterpreted if the two runs use different landmarks as their origins. Our conclusions concern what passes through the chosen exchange.
\clearpage
\FloatBarrier
\section*{AI Disclosure Statement}
AI assisted with polishing and editing of the manuscript. Authors are fully responsible for the code and the experimental results.

\section*{Impact Statement}
This paper presents work whose goal is to advance the field of machine learning. There are many potential societal consequences of our work, none of which we feel must be specifically highlighted here.

\bibliography{checked}
\bibliographystyle{icml2027}
\clearpage
\appendix
\onecolumn
\setlength{\intextsep}{7pt plus 1pt minus 1pt}
\setlength{\textfloatsep}{9pt plus 1pt minus 1pt}
\captionsetup[table]{skip=4pt}
\renewcommand{\thetable}{\thesection\arabic{table}}
\renewcommand{\theHtable}{app.\thesection.\arabic{table}}
\setcounter{table}{0}

\section*{\Large Appendix}
\noindent
\begin{tabular*}{\textwidth}{@{\extracolsep{\fill}}ll@{}}
\hyperref[app:models]{A. Training and exact sampling} &
\hyperref[app:local]{C. What can one waypoint explain?}\\
\hyperref[app:grid]{B. Replication and choice of times} &
\hyperref[app:visual]{D. Physical interventions in released models}
\end{tabular*}

\section{Training and Exact Sampling}\label{app:models}

\subsection{Exchanging the state while keeping the plan}

Suppose we interrupt a rotation transformer with just one block to go. By now it has read all twelve commands five times and we are about to give it an entirely different set for the last pass. This is possible because only the state goes from block to block. The commands enter each block afresh with learned vectors for their slots. We make all exchanges in evaluation mode, copying the whole state.

Our residual control embeds the flattened plan with a perceptron of two layers and concatenates it with the state at each update. A gated recurrent unit (GRU) on the planar task reads the whole embedded plan every time. Both permit the same exchange despite differences in access and parameter count. Given the initial observation and commands with independent coordinates uniform on $[-1,1]$, all models minimize squared error on the final observation alone.

\begin{table}[ht]
\centering
\caption{\textbf{Training on rotations.} The autoencoder and all four predictors share an optimizer schedule. We reuse discovery checkpoints. Replication time covers only optimization of the new encoders and predictors, excluding data preparation, graph setup and evaluation.}
\label{tab:settings}
\paperTable{4}{1.18}
\begin{tabularx}{\linewidth}{@{}P{117pt}X@{}}
\toprule
Setting & Value\\
\midrule
Training indices & Discovery 200 to 211, replication 320 to 331\\
State width and depth & 64 coordinates, 6 blocks or recurrent updates\\
Attention & 4 heads, feedforward expansion factor 2\\
\addlinespace[2.4pt]
Rendering & 9 channels of $16\times16$ pixels, Gaussian width $0.16$, field $[-1.25,1.25]^2$\\
Autoencoder & Hidden width 256, code width 12, 1,188,620 parameters\\
Transformer parameters & 36,172 tied, 203,532 untied\\
Residual parameters & 31,820 tied, 156,940 untied\\
\addlinespace[2.4pt]
Examples per index & 65,536 independent orientations, 524,288 predictor examples\\
AdamW & 6,000 updates, batch size 512, weight decay 0.01, gradient norm limit 1\\
Learning rate & 5\% warmup to $10^{-3}$, cosine decay to 1\% of peak\\
Replication & 3 jobs on one graphics processor each, 4 indices per job, 613 processor seconds total\\
\bottomrule
\end{tabularx}
\end{table}

\textbf{A shared camera.} Each column of a rotation matrix specifies the tip of a colored axis. Projecting these three tips into three orthographic views gives the nine centers of the Gaussian profiles, one per image channel (Table~\ref{tab:settings}). For each training index we fit an autoencoder with Gaussian error linear units to the flattened images. Its encoder, now frozen, supplies all four predictors with codes standardized coordinate by coordinate using the training means and variances.

\textbf{Paired initializations.} Within each architecture the two predictors start with the same block. One reuses it throughout training while the other updates initially identical copies separately. Tying thus changes both parameter count and gradient accumulation. As a check we compare initial outputs on a common minibatch and verify that the batch indices agree at three logged updates. For inference these four predictors and both cues together count as one training index.

\subsection{Command slots and physical time}

A command can come first under one cue and last under the other, yet its axis stays the same. To draw the initial signed unit quaternion, normalize four independent standard normals. For slot $j$ (counting from zero), multiply the current orientation on the right by

\begin{equation}
 Q_j=\big(\cos(0.4u_j),\, e_{j\bmod 3}\sin(0.4u_j)\big),
\end{equation}
where $e_0,e_1,e_2$ denote the coordinate axes. At each training index we shuffle the four slots for each axis independently and interleave the lists in axis order. Physical time counts commands along this sequence for the positive cue and in reverse for the negative cue. Both cues enter with the initial observation and share weights. Matching signed quaternions lets the forecaster distinguish opposite signs even though they render identically.

\newpage
\textbf{Two uses of matched paths.} Once we match the endpoints in~\eqref{eq:replica}, neither step zero nor step twelve supplies any further information. Their risks agree. Each interior step calls for a fresh match. For total donor variation, even the starts are independent, as are the plans. A common independent recipient serves each pair.

For a turn we drop the waypoint constraint and start the recipient with the donors on an independent plan. One pair with common cue and endpoints supplies all eleven turns. On the discovery pairs we fill in missing turns and check earlier scores against stored values.

\subsection{Sampling rotations through a waypoint}

It suffices to draw a string of commands with a given quaternion product. Indeed, once we prescribe $X_k$, the two products we require are $X_0^{-1}X_k$ and $X_k^{-1}X_H$, on disjoint sets of independent commands. For a segment of at most three commands there is nothing to draw. Its axes are distinct and the product determines all the commands on our support, so we simply leave them alone.

For a longer segment, draw all but the last three commands from the prior and divide out their product on the left. Write the quotient $(w,x,y,z)$ in the positively oriented basis $(e_i,e_j,\epsilon e_\ell)$, where $e_i,e_j,e_\ell$ are the last three axes in order and $\epsilon$ is their determinant. The required half angles satisfy

\begin{align}
 2a&=\operatorname{atan2}(2(wx-yz),1-2(x^2+y^2)),\nonumber\\
 2b&=\arcsin(2(wy+xz)),\nonumber\\
 2c&=\operatorname{atan2}(2(wz-xy),1-2(y^2+z^2)).
\end{align}
A solution requires $w>0$ and $a,b,c\in[-0.4,0.4]$. Since $|2b|<\pi/2$ and neither outer angle can wrap around, $(a,b,\epsilon c)/0.4$ is then the unique command triple. Padding with zero angles proves uniqueness for shorter segments as well.

The middle angle determines how often to keep a feasible draw. Express the infinitesimal rotations in a common frame and undo the first rotation. This leaves the first two axes orthogonal and tilts the third through $2b$ about the second. Their absolute triple product $\cos(2b)$ is the Jacobian into invariant volume up to a constant. With the product fixed, the proposed commands have conditional density proportional to the reciprocal Jacobian. Accepting with probability $\cos(0.8)/\cos(2b)$ and redrawing otherwise gives this density. Fresh samples match to within $3\cdot10^{-15}$ per coordinate in double precision.

\subsection{Sampling planar motion}

Given $(a_j,b_j)$, the robot turns by $0.4a_j$ and travels $0.25b_j$ along its new heading. At indices 220 to 231 the cue selects a uniform permutation fixed per index or its reverse. Starts are uniform in $[-0.5,0.5]^2$ with uniform heading. Both models use the same minibatches to predict position and the cosine and sine of heading.

For finite changes, even in the reference for total variation, we give both donors the same fresh start and the same turns at executed steps $2,3,11,12$. The recipient leaves from there on an independent plan. The derivative experiment needs no such restriction on turns.

Consider the last two moves. Given the intervening turn, we can work backwards from the final heading to recover both directions. Resolving the displacement along them gives the two distances. The same argument works at the start of the trip, and a single move is determined outright. For a longer segment leave out the last free turn and two successive distances straddling the largest fixed turn in absolute value. Draw the rest, solve for the turn modulo $2\pi$ and recover the distances as above. Reject solutions outside the unit box.

Here the Jacobian into heading and position is block triangular, of absolute determinant $0.4(0.25)^2|\sin(0.4a_j)|$ for intervening turn $a_j$. Everything in this expression was fixed before the draw. Hence all feasible draws have the right weight, except for collinearity, an event of probability zero. Position and heading codes match within $2.1\cdot10^{-14}$.

\textbf{Pendulum.} We train a separate network for each architecture and order of execution (indices 160 to 171). From independent uniform draws of angle on $[-\pi,\pi]$ and velocity on $[-6,6]$ we take six updates per torque,
\[
 v'=\operatorname{clip}_{[-8,8]}(v+(15\sin q+6u)/60),\qquad q'=q+v'/60,\qquad X=(\cos q,\sin q,v/4).
\]
We allow clipping in training but redraw for local tests until the bounds are never reached. Each update is then invertible.

\clearpage
\section{Replication and Choice of Times}\label{app:grid}
\setcounter{table}{0}

\subsection{Replication across training indices}

The first and last blocks of Table~\ref{tab:tests} use different plans on the same networks. Only independent training runs count as replications. We specified the first block in an internal note before training. For the second we fixed the mean schedules after discovery but before scoring the new fits. We chose the robot tests in the third after inspecting local responses but before scoring turns.

Let $a_i$ be the paired difference at index $i$, averaged over cues before rounding. Under independent sign symmetry the exact probability for both tails is the fraction of $2^{12}$ sign patterns satisfying $|\sum_i s_i a_i|\geq|\sum_i a_i|$. Holm's correction covers each block separately and excludes prior exploration. Marginal intervals span the middle 95\% of 50,000 means from resampling whole indices with replacement.

\begin{table}[ht]
\centering
\caption{\textbf{Gains across training indices.} Gains and limits use a scale of 100. Positive counts indices with a gain. Direction denotes mean cosine and block two gives skill. Local tests compare a fixed time with ordered times fitted on calibration paths or times chosen freely per layer and path.}
\label{tab:tests}
\paperTable{3}{1.08}\footnotesize
\begin{tabularx}{\linewidth}{@{}P{39pt}P{126pt}*{6}{Y}@{}}
\toprule
& & & \multicolumn{2}{c}{95\% interval} & & \multicolumn{2}{c}{$p$ value}\\
\cmidrule(lr){4-5}\cmidrule(l){7-8}
Model & Contrast & Gain & Lower & Upper & Positive & Raw & Holm\\
\midrule
Tied & Forecast gain over fixed & 0.70 & 0.31 & 1.15 & 11 & 0.00439 & 0.00879\\
Tied & Skill over shuffle & 8.36 & 5.53 & 11.65 & 12 & 0.00049 & 0.00488\\
Tied & Direction over shuffle & 6.62 & 4.74 & 8.69 & 12 & 0.00049 & 0.00488\\
Tied & Skill over even & 6.92 & 3.47 & 10.58 & 10 & 0.00293 & 0.00879\\
Tied & Direction over even & 5.22 & 2.75 & 7.84 & 11 & 0.00146 & 0.00586\\
\addlinespace[2pt]
Untied & Forecast gain over fixed & 2.63 & 1.96 & 3.27 & 12 & 0.00049 & 0.00488\\
Untied & Skill over shuffle & 13.85 & 9.53 & 18.12 & 12 & 0.00049 & 0.00488\\
Untied & Direction over shuffle & 8.74 & 6.11 & 11.37 & 12 & 0.00049 & 0.00488\\
Untied & Skill over even & 1.71 & $-2.44$ & 5.45 & 8 & 0.43018 & 0.43018\\
Untied & Direction over even & 5.46 & 4.29 & 6.70 & 12 & 0.00049 & 0.00488\\
\midrule
Tied & Frozen over even & 7.73 & 6.29 & 9.25 & 12 & 0.00049 & 0.00195\\
Tied & Refit over frozen & $-0.81$ & $-3.12$ & 1.55 & 4 & 0.51953 & 1.00000\\
\addlinespace[2pt]
Untied & Frozen over even & 1.42 & $-1.88$ & 4.81 & 6 & 0.43945 & 1.00000\\
Untied & Refit over frozen & 0.28 & $-1.89$ & 2.58 & 6 & 0.81738 & 1.00000\\
\midrule
Robot & Direction over shuffle & 2.84 & 1.50 & 4.24 & 11 & 0.00244 & 0.00244\\
Robot & Frozen direction over even & 2.24 & 1.50 & 2.91 & 11 & 0.00098 & 0.00195\\
Robot & Frozen skill over even & 2.65 & 1.69 & 3.65 & 12 & 0.00049 & 0.00146\\
\midrule
Tied & Local calibrated gain & 2.65 & 1.45 & 4.25 & 11 & 0.00098 & 0.00195\\
Tied & Local adaptive gain & 4.20 & 3.15 & 5.56 & 12 & 0.00049 & 0.00195\\
\addlinespace[2pt]
Untied & Local calibrated gain & 6.82 & 4.57 & 9.06 & 12 & 0.00049 & 0.00195\\
Untied & Local adaptive gain & 8.77 & 7.35 & 10.13 & 12 & 0.00049 & 0.00195\\
\bottomrule
\end{tabularx}
\end{table}

\textbf{Two denominators.} For a common recipient and independent donors let $V$ sum half the mean squared output difference over layers. Both start and plan vary for rotations, whereas the robot donors share a start and four turns. On test paths let $B=\sum_p S_p(0)$ and $S(s)=\sum_p S_p(s_p)$. Matching endpoints leaves a share $B/V$ unexplained. The schedule explains $1-S(s)/B$ of this remainder. Its gain over a fixed time, $[S(s_{\mathrm{fixed}})-S(s)]/V$, uses total variation.

\textbf{How hard are the turns?} For each model and cue we run all $512\times11$ pairs of revised plans from the common start. Substituting the prediction difference at turn $k$ for $y_{ip}$ in~\eqref{eq:grid} keeps the physical targets and denominator intact. Despite little transfer, the robot GRU beats the transformer here (Table~\ref{tab:reruns}).

\begin{table}[!ht]
\centering
\caption{\textbf{Skill (\%) on complete revised plans.} The controls are residual networks for rotations and a GRU for the robot. Brackets give marginal 95\% intervals.}
\label{tab:reruns}
\paperTable{4}{1.13}\footnotesize
\begin{tabularx}{\linewidth}{@{}P{85pt}*{3}{Y}@{}}
\toprule
Predictor & New rotations, tied & New rotations, untied & Robot\\
\midrule
Transformer & 63.50 [60.70, 66.81] & 86.04 [84.03, 88.03] & 96.82 [96.73, 96.94]\\
Control & \textbf{84.41} & \textbf{97.05} & \textbf{98.44} [98.33, 98.53]\\
\bottomrule
\end{tabularx}
\end{table}

\clearpage
\subsection{Separating order, direction and physical accuracy}

For calibration losses $c_{pk}$, the best fixed time minimizes the column sum. Allowing time to advance (Table~\ref{tab:forecasts}) gives the recurrence $d_{1k}=c_{1k}$ and $d_{pk}=c_{pk}+\min_{j\leq k}d_{p-1,j}$, where $j=k$ permits repeats. In backtracking from the last row minimum, ties favor earlier times. In scoring turns, tied layers split the weight equally. Only interior turns matter since matching forces zero contrast at the endpoints. All five selected turns have nonzero targets and responses on every trial.

\begin{table}[ht]
\centering
\caption{\textbf{Forecasts and direction.} $B/V$ is the share left after matching endpoints (\%). Fixed and Moving explain fractions of it (\%). Over even uses points of total variation. Direction gains ($\times100$) use stacked, mean or mean squared trial cosines.}
\label{tab:forecasts}
\paperTable{3}{1.10}\footnotesize
\begin{tabularx}{\linewidth}{@{}P{94pt}*{7}{Y}@{}}
\toprule
& \multicolumn{4}{c}{Forecast} & \multicolumn{3}{c}{Direction gain over shuffle}\\
\cmidrule(lr){2-5}\cmidrule(l){6-8}
Model & $B/V$ & Fixed & Moving & Over even & Stack & Trial & Square\\
\midrule
Discovery, tied & 24.18 & 51.36 & 56.70 & 2.58 & 10.61 & 10.06 & 6.02\\
Discovery, untied & 25.05 & 51.64 & 61.29 & 4.33 & 9.91 & 9.27 & 4.88\\
\addlinespace[2pt]
New, tied & 23.39 & 50.42 & 53.33 & 2.17 & 6.96 & 6.62 & 3.71\\
New, untied & 25.48 & 49.20 & 59.17 & 4.87 & 9.28 & 8.74 & 4.57\\
\addlinespace[2pt]
Residual, tied & 6.41 & 31.76 & 31.67 & 0.47 & 0.08 & 0.01 & 0.06\\
Residual, untied & 8.14 & 45.90 & 45.77 & 0.69 & 0.33 & 0.21 & 0.19\\
\addlinespace[2pt]
Robot, attention & 2.75 & 56.40 & 59.28 & 0.32 & 2.85 & 2.84 & 1.47\\
Robot, GRU & 0.94 & 34.56 & 34.76 & 0.08 & $-0.16$ & $-0.15$ & 0.01\\
\bottomrule
\end{tabularx}
\end{table}

Permuting the five columns $t'_{ip}=t_{i,s_p}$ keeps repeated times. Across all $5!$ permutations every layer sees every column equally often, leaving both squared norms unchanged. Skill gain is twice the excess of the aligned sum of dot products over its permutation mean, divided by $\sum_{i,p}\norm{t'_{ip}}^2$. For direction we subtract the matrix mean of trial cosines from the diagonal mean. Varying amplitude alone in a test case gives zero gain this way and over $0.5$ by stacking.

\begin{table}[ht]
\centering
\caption{\textbf{All eleven turns.} Mix averages five losses. From 256 calibration pairs, Single selects one layer and Select picks a layer per turn. Match fixes layer frequencies~\eqref{eq:allocation}, Scale rescales predictions and Blend interpolates. $C$ uses inferred timing and $C^0$ even spacing.}
\label{tab:turns}
\paperTable{3}{1.10}\footnotesize
\begin{tabularx}{\linewidth}{@{}P{94pt}*{8}{Y}@{}}
\toprule
& \multicolumn{3}{c}{Skill (\%)} & \multicolumn{3}{c}{Gain over even (pp)} & \multicolumn{2}{c}{Mean cosine}\\
\cmidrule(lr){2-4}\cmidrule(lr){5-7}\cmidrule(l){8-9}
Model & Mix & Single & Select & Match & Scale & Blend & $100C$ & $100C^0$\\
\midrule
Discovery, tied & $-9.18$ & $-0.75$ & 21.17 & 7.76 & 6.56 & 11.36 & 34.32 & 28.08\\
Discovery, untied & $-23.64$ & $-12.36$ & 2.85 & 8.15 & 3.87 & 6.97 & 25.12 & 20.02\\
\addlinespace[2pt]
New, tied & $-10.42$ & $-1.22$ & 16.89 & 4.92 & 4.75 & 11.56 & 30.02 & 24.79\\
New, untied & $-24.61$ & $-11.83$ & 3.58 & 8.30 & 3.62 & 6.15 & 23.96 & 18.50\\
\addlinespace[2pt]
Residual, tied & $-11.68$ & $-8.88$ & $-8.99$ & 0.09 & 0.00 & 3.96 & 1.27 & 0.96\\
Residual, untied & $-14.07$ & $-1.96$ & $-1.36$ & $-0.72$ & $-0.11$ & 5.65 & 4.13 & 5.04\\
\addlinespace[2pt]
Robot, attention & 7.24 & 14.65 & 18.65 & 0.14 & 2.54 & 2.36 & 27.14 & 24.84\\
Robot, GRU & $-1.35$ & $-0.22$ & $-0.23$ & 0.11 & 0.01 & 0.33 & 1.19 & 0.98\\
\bottomrule
\end{tabularx}
\end{table}

\textbf{Scale and interpolation.} Both schedules in Table~\ref{tab:turns} can use $\sum_i\langle y_{ip},t_{ik}\rangle/\sum_i\norm{y_{ip}}^2$ from separate calibration pairs at layer $p$ and turn $k$. Interpolation averages outputs at coincident times, joins distinct times linearly and clamps beyond the extremes. Averaging can shrink poor predictions, as in the residual controls.

\textbf{Transfer.} Only for transfer to fresh indices do we average schedules over all 24 discovery combinations of index and cue within a sharing scheme, retaining full precision for ties. A second rule chooses the layer of least mean loss per turn after dividing each combination's loss by its total target energy (Table~\ref{tab:lookup}).

\begin{table}[!ht]
\centering
\caption{\textbf{Timing rules from rotations.} For tied models we report rounded mean times by layer and selected layers by turn. Untied models use their own lookup. Limits give marginal 95\% intervals.}
\label{tab:lookup}
\paperTable{3}{1.10}\footnotesize
\begin{tabularx}{\linewidth}{@{}P{224pt}*{3}{Y}@{}}
\toprule
Mean schedule, tied & \multicolumn{3}{c}{3.33, 5.96, 7.25, 7.83, 8.25}\\
Lookup, tied & \multicolumn{3}{c}{1, 1, 1, 1, 2, 2, 2, 3, 3, 3, 4}\\
\midrule
Secondary test & Estimate & Lower & Upper\\
\midrule
New rotations, tied lookup skill (\%) & 16.18 & 12.90 & 19.77\\
New rotations, untied lookup skill (\%) & $-5.19$ & $-13.77$ & 3.05\\
Robot, tied lookup gain over even (pp) & 6.07 & 3.76 & 8.46\\
\bottomrule
\end{tabularx}
\end{table}

\clearpage

\section{What Can One Waypoint Explain?}\label{app:local}
\setcounter{table}{0}

\subsection{The best local readout}

There are two equivalent ways to give the readout credit for knowing the destination. One is to score it only on perturbations in the range of $P$. Another is to score the full derivative and allow a free linear term in $X_H$. To see why the minima agree, recall that the rows of $G$ span the orthogonal complement of the range of $P$. An endpoint term can therefore absorb any discrepancy in those directions without affecting the fit on the others.

On the remaining directions write $J$ for the projected response derivative, $B$ for the projected waypoint derivative and $Q=B^\dagger B$. Each row of $\Lambda B$ belongs to the range of $Q$. Splitting the error into orthogonal components gives
\[
 \norm{J-\Lambda B}_F^2=\norm{J(I-Q)}_F^2+\norm{JQ-\Lambda B}_F^2.
\]
With $\Lambda=JB^\dagger$ the second term vanishes. The value at the original plan is of no concern here, as we can set the intercept afterwards. What we cannot do in Proposition~\ref{prop:local} is choose a completely new function at every perturbation of that plan. Throughout a neighborhood, with $R$ and $C$ held fixed, we must draw from the same finite list. How we pick from the list is immaterial. In fact the proof uses differentiability of the response and of each composed candidate only at the original plan. It would not apply if the readouts themselves needed a discontinuous coordinate change there or had access to extra donor commands.

\textbf{A clock between steps.} Suppose $B$ now contains the rows for two neighboring states. A scalar can account for at most one more direction. In fact, for any positive singular value of $J(I-Q)$ the corresponding right singular vector belongs to the range of $P$ and is orthogonal to the rows of $B$. Taking the inner product of the commands with the leading such vector attains~\eqref{eq:clock}. This model includes spherical interpolation with a differentiable time fraction. Since $X_0$ is fixed and $GP=0$, an endpoint cannot improve on the nearest interior pair. We try every interior pair of adjacent steps, or all 55 pairs when we drop adjacency.

\textbf{Dimension.} In the rotation experiment we can give the observer the first three right singular vectors of $J$ in place of the derivatives of an orientation. More generally truncation at $d$ gives the best approximation of rank at most $d$. This is a generous comparison, since we need never reconcile the vectors on different trips. Also a waypoint near either end of a trip may offer fewer than $d$ independent directions.

\begin{table}[ht]
\centering
\caption{\textbf{Choosing times in advance or in hindsight.} Entries give the percentage missed at fixed destination. Times fitted on independent plans (Calibrated) or each test plan (Per input) may be common to all layers (Fixed), nondecreasing (Moving) or unrestricted (Separate). Controls allow two times or permute command slots before fitting one time. Residual models use the new runs.}
\label{tab:waypointchoices}
\paperTable{3}{1.13}\footnotesize
\begin{tabularx}{\linewidth}{@{}P{94pt}*{8}{Y}@{}}
\toprule
& \multicolumn{3}{c}{Calibrated} & \multicolumn{3}{c}{Per input} & \multicolumn{2}{c}{Controls}\\
\cmidrule(lr){2-4}\cmidrule(lr){5-7}\cmidrule(l){8-9}
Model & Fixed & Moving & Separate & Fixed & Moving & Separate & Two & Random\\
\midrule
Discovery, tied & 47.19 & 42.79 & 42.75 & 40.52 & 35.73 & 34.92 & 10.33 & 49.76\\
Discovery, untied & 43.33 & 36.35 & 36.21 & 39.42 & 31.60 & 30.54 & 8.80 & 49.21\\
\addlinespace[2pt]
New, tied & 48.44 & 45.78 & 45.37 & 40.79 & 37.32 & 36.59 & 10.75 & 49.54\\
New, untied & 45.98 & 39.15 & 38.63 & 41.54 & 34.10 & 32.77 & 9.60 & 49.05\\
\addlinespace[2pt]
Residual, tied & 53.26 & 53.36 & 53.35 & 39.79 & 39.11 & 38.35 & 10.83 & 49.00\\
Residual, untied & 48.44 & 48.38 & 48.29 & 39.42 & 38.40 & 37.38 & 11.42 & 49.22\\
\addlinespace[2pt]
Robot, attention & 46.34 & 44.23 & 44.15 & 40.47 & 37.92 & 37.47 & 19.83 & 72.03\\
Robot, GRU & 62.06 & 61.91 & 61.90 & 54.71 & 54.39 & 54.11 & 35.03 & 74.12\\
\addlinespace[2pt]
Pendulum, attention & 40.56 & 40.91 & 41.04 & 26.76 & 25.93 & 25.38 & 10.32 & 55.31\\
Pendulum, residual & 22.98 & 23.24 & 22.88 & 17.77 & 16.83 & 15.36 & 4.94 & 55.78\\
\bottomrule
\end{tabularx}
\end{table}

In the tied residual network (Table~\ref{tab:waypointchoices}), letting time advance helps slightly in hindsight but hurts on fresh plans. The untied control keeps a small gain on fresh plans. Both rotation transformers keep a larger gain.

\textbf{Computing all cuts at once.} Make six copies of the command tensor, one for each read, and differentiate with respect to them as if they were separate inputs. The sum up to read $p$ now gives exactly the derivative we want at cut $p$, since only the state persists. One backward pass per output coordinate thus suffices. We work in double precision with a relative singular value cutoff of $10^{-9}$ (discarding equality). All endpoint Jacobians have the expected rank. For the random mask, one permutation of slots per plan serves all layers, with the two robot coordinates kept together.

\clearpage
\subsection{Prediction error and the direction of physical change}

Just before the last block, a single read separates our sum from the derivative of the ordinary prediction. Adding that read and projecting gives $O$ from Section~\ref{sec:error} without further differentiation. Since the target has zero derivative along these directions, the entire signal comes from prediction error.

\textbf{Fitting the coefficient.} On plan $i$, put $Q_k=B_k^\dagger B_k$. The readout can absorb any multiple of $J_{ip}Q_k$ or $O_iQ_k$. Only the remainders matter. Regressing $U_{ipk}=J_{ip}(I-Q_k)$ on $V_{ik}=O_i(I-Q_k)$ gives
\begin{equation}
 \alpha_{pk}=\frac{\sum_i\langle U_{ipk},V_{ik}\rangle_F}{\sum_i\norm{V_{ik}}_F^2},
 \qquad
 c_{pk}=\sum_i\norm{U_{ipk}-\alpha_{pk}V_{ik}}_F^2 .
\end{equation}
We use zero if the denominator vanishes, since the cost then stays constant. Both fixed and moving schedules minimize total cost with a coefficient per layer. We keep the times and coefficients on fresh plans and normalize by the original projected energy. Only the analyst has $O$, which uses reads beyond the cut.

In hindsight we fit a coefficient at every candidate time for each trial and cut before choosing the time. We multiply the derivative directly. Differentiating the product of a varying coefficient and the error \emph{value} would give an extra term.

\begin{table}[ht]
\centering
\caption{\textbf{Prediction error and physical direction.} Fixed and Moving use calibrated coefficients. Scalar and Matrix fit each plan separately. The last columns omit the error term and give mean prefix cosine times 100, the percentage of positive cosines and derivative skill (\%).}
\label{tab:errorsign}
\paperTable{2.2}{1.09}\footnotesize
\begin{tabularx}{\linewidth}{@{}P{84pt}*{7}{Y}@{}}
\toprule
& \multicolumn{4}{c}{Missed at fixed destination with error term (\%)} & \multicolumn{3}{c}{Without an error term}\\
\cmidrule(lr){2-5}\cmidrule(l){6-8}
Model & Fixed & Moving & Scalar & Matrix & Cosine & Positive & Skill\\
\midrule
Discovery, tied & 16.50 & 10.31 & 8.28 & 0.00 & 40.08 & 91.44 & 12.95\\
Discovery, untied & 26.00 & 17.55 & 13.86 & 0.00 & 40.97 & 89.82 & 16.82\\
\addlinespace[2pt]
New, tied & 14.58 & 10.24 & 8.08 & 0.00 & 36.18 & 89.73 & 8.05\\
New, untied & 28.06 & 19.40 & 15.46 & 0.00 & 39.54 & 88.46 & 14.36\\
\addlinespace[2pt]
Residual, tied & 13.01 & 12.96 & 8.74 & 0.00 & 1.36 & 51.49 & $-10.50$\\
Residual, untied & 40.34 & 40.28 & 28.07 & 0.00 & 12.90 & 73.40 & $-4.19$\\
\addlinespace[2pt]
Robot, attention & 21.54 & 19.35 & 16.12 & 9.53 & 38.71 & 91.39 & 17.05\\
Robot, GRU & 31.97 & 31.93 & 27.21 & 17.64 & 4.60 & 61.37 & $-0.52$\\
\addlinespace[2pt]
Pendulum, attention & 11.90 & 11.55 & 5.87 & 2.25 & 41.35 & 84.87 & $-5.77$\\
Pendulum, residual & 17.06 & 17.10 & 10.31 & 4.83 & 52.15 & 94.38 & 15.16\\
\midrule
\multicolumn{8}{@{}l}{Scalar intervals across training indices for new rotations\qquad Tied\enspace \interval{7.80, 8.41}\qquad Untied\enspace \interval{13.59, 17.41}}\\
\bottomrule
\end{tabularx}
\end{table}

In the new rotation transformers a scalar multiple of $O$ and a waypoint explain most of the response at fixed destination (Table~\ref{tab:errorsign}). The late times also move forward (Table~\ref{tab:shift}). With a matrix we get a perfect fit. This tells us little about timing. The twelve rows of $O$ together with the waypoint rows may span all nine remaining input dimensions.

\textbf{Prefix or suffix?} Let $D_k$ keep the first $k$ commands in execution order. Propagating $B_k$ through the suffix gives $G D_k P$, with the same row space if the suffix is locally invertible in the state. Exchanging the two masks merely changes the sign, since $GP=0$ implies
\begin{equation}
 G(I-D_k)P=-G D_k P.
 \label{eq:reverse}
\end{equation}
Negating the readout absorbs the sign. Here we have kept the path intact and changed which commands we perturb. Executing them in reverse order would generally change the path.

To distinguish the signs we keep the physical target coordinates. Donor and recipient start with identical inputs. After the cut the network reads only recipient commands. At each independently calibrated step $k$, we apply just the prefix of a projected change. The encoded destination then has derivative $T=(\partial_{X_H}h)G D_k P$. For rotations, $h$ includes the renderer and trained camera. The random control in Table~\ref{tab:waypointchoices} changes only the mask. We report the Frobenius cosine of $J_p$ and $T$ per plan and layer and the skill $1-\sum\norm{J_p-T}_F^2/\sum\norm T_F^2$.

Most cosines on fresh plans are positive for the rotation and robot transformers. By the fifth layer of the new rotation models the means barely clear zero ($0.042$ tied, $0.037$ untied). This exploratory test gives little support for extending the early shift in influence through the last layer.

\clearpage
\begin{table}[ht]
\centering
\caption{\textbf{The late estimates move forward.} Mean fitted steps in the new tied rotation transformers (Figure~\ref{fig:local}). Dashes mark unreported means. The coefficient on prediction error grows from $0.15$ in the first layer to $0.98$ in the last.}
\label{tab:shift}
\paperTable{4}{1.16}
\begin{tabularx}{\linewidth}{@{}P{145pt}*{5}{Y}@{}}
\toprule
Fit & Layer 1 & Layer 2 & Layer 3 & Layer 4 & Layer 5\\
\midrule
Waypoint alone & 3.17 & \noentry & 7.21 & \noentry & 5.46\\
Waypoint and prediction error & 3.17 & 6.25 & 8.83 & 9.00 & 9.00\\
\bottomrule
\end{tabularx}
\end{table}

\subsection{Constructed paths and known algorithms}

\textbf{A numerical check.} For this check we dispense with the sum over reads and actually copy the state. Even after doing so, the predictions on two identical inputs differ by less than $10^{-13}$. As a check on the sum itself, take a random unit direction in command space and a centered difference with step $10^{-5}$. Across the controlled experiments, on 16 examples per training index and sign, the largest absolute discrepancy is below $2\cdot10^{-9}$.

\textbf{Two routes through one waypoint.} We want a change of commands $v$ for which $Gv=B_kv=0$ at the step $k$ selected by the oracle. A leading right singular vector of $J_p(I-Q_k)$ does the job whenever the leading singular value is positive. At finite radius the two paths $u\pm rv$ can still miss the desired states by terms of higher order. We start with $r=0.05$.

To correct the prefix we leave the suffix at its original commands and apply the pseudoinverse of the original masked endpoint derivative to the final quaternion discrepancy. Interchanging the roles of prefix and suffix gives a separate correction for the suffix. After at most nine iterations, a discrepancy above $10^{-11}$ or a command outside the unit box triggers another attempt at half the radius. Joining the corrected segments gives a complete path on which to verify both constraints.

Each of the 15,360 pairs per sharing scheme uses a common unaltered recipient. The smallest accepted radius is $2.44\cdot10^{-5}$. Agreement with the predicted contrast $2rJ_pv$ (Table~\ref{tab:finitecheck}) concerns directions chosen to elicit large changes. Random detours could behave quite differently.

\begin{table}[ht]
\centering
\caption{\textbf{Finite displacements in rotation transformers.} Contrast measures the root mean squared distance between standardized codes. For relative error we divide the sum of squared prediction discrepancies by the sum of squared observed contrasts, then average the ratios.}
\label{tab:finitecheck}
\paperTable{4}{1.16}
\begin{tabularx}{\linewidth}{@{}P{95pt}*{3}{Y}@{}}
\toprule
Model & Initial radius accepted & Contrast & Relative error\\
\midrule
Tied & 87.62\% & 0.145 & $7.83\cdot10^{-7}$\\
Untied & 87.29\% & 0.151 & $\boldsymbol{6.45\cdot10^{-7}}$\\
\bottomrule
\end{tabularx}
\end{table}

\textbf{Products of rotations.} On 128 inputs a balanced tree forms the products on either side of a cut independently of the starting orientation. Applying first the prefix and then the suffix to that orientation agrees with serial execution to within $6\cdot10^{-16}$ in double precision for both the true quaternion output and its donor derivative.

Fitting the cuts independently recovers the exact sequence in Table~\ref{tab:knowncomputations}. Averaging two continuations gives a useful counterexample to interpreting a good fit of low rank as evidence for a single waypoint.

\begin{table}[ht]
\centering
\caption{\textbf{Rotation controls.} Fixed time uses the same step at all cuts on a plan. The last column reports the fraction of sensitivity missed at fixed destination.}
\label{tab:knowncomputations}
\paperTable{4}{1.16}
\begin{tabularx}{\linewidth}{@{}P{190pt}P{163pt}Y@{}}
\toprule
Physical steps & Information available & Missed fraction\\
\midrule
$(2,4,6,8,10)$ & Fixed time & $0.3757$\\
 & Correct time per layer & $<10^{-12}$\\
\addlinespace[2.4pt]
Six at every cut & Fixed time & $<10^{-12}$\\
\addlinespace[2.4pt]
Mean continuation at steps two and ten & One waypoint & $0.3676$\\
 & Any map of rank at most three & $<10^{-12}$\\
\bottomrule
\end{tabularx}
\end{table}

The construction extends to arbitrary deterministic transitions. Products become compositions of maps on disjoint intervals, and a node spanning the first $k$ actions stores a map on all allowed starts. Exchanging that node while retaining the recipient suffix gives the serial continuation for any common start $x$, even if the tree never stores the corresponding intermediate state. However expensive these maps may be to store, the exchanges alone give no lower bound on serial computation.

\clearpage
\section{Physical Interventions in Released Models}\label{app:visual}
\setcounter{table}{0}

\subsection{One changed position in TwoRoom}

Imagine starting against a wall and trying to move into it and back. In one order the wall stops the first move. In the other we finish where we started. We require a separation of ten pixels at $k$ and none elsewhere. All accepted pairs also agree in terminal target code on the stored FlexiWorld grid.

For FlexiWorld we use the TwoRoom release (seed 3072) with its official encoder for plans of varying length. A symmetric first swap requires some room on either side of the starting point. Our starts lie one or two steps from the wall, with 16 existing contexts per side and distance, chosen independently of the model responses.

With the initial height, vertical signs and an independent uniform sequence of recipient horizontal signs fixed, there are 1,024 possible donor sequences. For a given $k$ we need only visit those with signs $(+1,-1)$ at $k,k+1$. Swapping these two signs generates each candidate pair exactly once, although the same path can occur again at a different $k$.

\begin{table}[ht]
\centering
\caption{\textbf{TwoRoom geometry in pixels.} The agent attempts to move five pixels along each axis. At the sampled heights the wall has no opening.}
\label{tab:wall}
\paperTable{4}{1.20}
\begin{tabularx}{\linewidth}{@{}P{160pt}X@{}}
\toprule
Quantity & Rule\\
\midrule
FlexiWorld starting height & Uniform on $[114,152]$ with spacing $1/16$\\
C25 height & Start in $[122,148]$, stay in $[73,197]$\\
\addlinespace[2.4pt]
Position limits & Clamp both coordinates to $[21,203]$\\
Wall from the left & If $x$ crosses $100$, set $x=99.5$\\
Wall from the right & If $x$ crosses $124$, set $x=124.5$\\
\bottomrule
\end{tabularx}
\end{table}

\textbf{Moving the split.} With a common recipient suffix there are only $2^h$ prefixes to run for a split at $h$. The second call takes the initial code with a null condition and the predicted code with the encoded suffix, agreeing with ordinary execution of spliced plans within $10^{-4}$ per coordinate. The splits $h\in\{2,3,5,7,8\}$ use the same 116,224 pairs as the single call, where all ten commands accompany the initial code and we switch to recipient conditioning after an interior block.

\textbf{Longer histories.} In C25~\citep{c25release} the history itself occupies three slots, one per frame. We copy them together, leaving the recipient to supply the flattened sequence of 25 normalized commands for adaptive layer normalization in the remaining blocks. This release (\texttt{65104992}) has six blocks and a vision transformer producing 192 coordinates per frame, with 18,034,878 parameters in all.

Two steps toward the wall provide the history for independent paths in the same strata (Table~\ref{tab:wall}). With vertical signs fixed, sampling 32 admissible swaps per context and interior step gives 49,152 swaps across 64 contexts. Draws use replacement, with independent signs elsewhere. The largest forward discrepancy rounds up to $2.4\cdot10^{-7}$.

\begin{table}[ht]
\centering
\caption{\textbf{Detours in TwoRoom.} Peak is the largest share at each cut. Nominal uses the rounded time under even spacing or the actual split. Ordinary predictions involve no exchange and have no nominal time. Scale compares a detour with replacing the whole plan. Entries are percentages averaged over cuts with pointwise intervals over contexts.}
\label{tab:visualscale}
\paperTable{4}{1.18}
\begin{tabularx}{\linewidth}{@{}P{105pt}*{3}{Y}@{}}
\toprule
Response & Peak (\%) & Nominal (\%) & Scale (\%)\\
\midrule
FlexiWorld, internal & 25.57 \interval{24.46, 26.93} & 10.03 \interval{9.42, 10.62} & 0.139 \interval{0.129, 0.151}\\
Five actual splits & 98.00 \interval{97.86, 98.15} & 98.00 \interval{97.86, 98.15} & 11.205 \interval{10.844, 11.620}\\
All nine splits & 98.04 \interval{97.92, 98.18} & 98.04 \interval{97.92, 98.18} & 11.748 \interval{11.475, 12.040}\\
\addlinespace[2.4pt]
FlexiWorld, ordinary & 47.23 \interval{45.65, 48.83} & \noentry & 0.345 \interval{0.326, 0.363}\\
\midrule
C25, internal & 8.71 \interval{8.29, 9.29} & 5.97 \interval{5.63, 6.29} & 0.093 \interval{0.087, 0.101}\\
C25, ordinary & 6.83 \interval{6.37, 7.44} & \noentry & 0.076 \interval{0.073, 0.079}\\
\bottomrule
\end{tabularx}
\end{table}

\textbf{Averages.} A path can enter several columns of Figure~\ref{fig:pulse}. We therefore bootstrap whole contexts within strata (20,000 draws) and average $E_{pk}$ across contexts before normalizing. A single fixed step would still require zeros elsewhere even if paths differ by column.

For Scale divide the mean over steps by twice the variance within context, averaging each over contexts first. The population is the full FlexiWorld grid or 1,024 independent horizontal sequences per C25 context.

\clearpage
\subsection{Timing the pusher in Push-T}

In this experiment the pusher never gets as far as the T. This restriction lets us work out the physical derivative exactly even though the predictors see images. Fast-LeWM (\texttt{f95379fe}, object model) and LeWM (\texttt{22b330c2}, Push-T) use their respective encoders on the same trials. We take the first donor in each of the first 64 scenes of two existing panels with independent seeds, one panel for fitting and one for testing, without consulting the predictions.

\textbf{Free motion.} With a fixed goal and the native simulator at resolution 64, the pusher begins at rest. Its position, the center of the T and the angle of the T are uniform in the respective domains
\[
(x,y)_{\rm pusher}\in [100,144]\times[180,332],\quad
(x,y)_{\rm T}\in [368,383]\times[190,322],\quad
\theta\in[-0.6,0.6].
\]
At the beginning of a primitive step set $b$ to the current position plus 100 times the command, a centered Gaussian of standard deviation $0.15$ independently on each axis before rejection. On each axis hold $b$ fixed for ten applications of
\begin{equation}
 v'\gets v+0.01(100(b-x)-20v),\qquad x'\gets x+0.01v'.
\end{equation}
We discard the trial at the first exit from $(28,223)\times(28,484)$. Within this box the pusher is free of contact. Thus to obtain, say, the derivative with respect to the first horizontal command, we can start at zero, put a one in that slot and zeros elsewhere, and run the same equations. For~\eqref{eq:tangent} we collect these columns in separate blocks for each axis and normalize the nonzero rows.

\textbf{Which history to copy.} There are two reasonable interpretations of a split in LeWM. After each group of five commands we can hand over the entire history, commands included. This just gives an ordinary rollout with a variable prefix and fixed suffix. We obtain its derivative by masking out the suffix. A more stringent test hands over only the last of the predicted codes, leaving the rest of the history and all conditioning to the recipient.

Fast-LeWM sees the same five groups in one call. Here we interrupt a transition. The donor supplies the fused input and conditioning up to the cut, after which the recipient inherits only the residual.

\textbf{Precision.} We differentiate the networks by centered differences in all 50 coordinates in double precision. On the first two examples of each panel, going from a step of $10^{-5}$ to half that step makes a relative difference of less than $3\cdot10^{-9}$ in Frobenius norm. With no change of plan we recover the native single precision prediction within $8\cdot10^{-6}$ per coordinate.

A common time across cuts gives step 21 for Fast-LeWM and step 11 for either interpretation of the LeWM split.

\begin{table}[ht]
\centering
\caption{\textbf{The latest LeWM code retains most of the timing gain.} $F$, $L$ and $FL$ follow Table~\ref{tab:rank}. Moving gain is the reduction in miss over a common time, in points of retained sensitivity. Intervals use 20,000 resamples of evaluation scenes at fixed schedule and checkpoint. Bold compares the two LeWM histories.}
\label{tab:pushtiming}
\paperTable{3}{1.13}\footnotesize
\begin{tabularx}{\linewidth}{@{}P{71pt}*{4}{Y}@{}}
\toprule
Interface & Retained $F$ (\%) & Oracle miss $L$ (\%) & Absolute $FL$ (\%) & Moving gain (pp)\\
\midrule
Fast-LeWM & 0.93 \interval{0.87, 0.99} & 58.16 \interval{56.05, 60.26} & 0.54 \interval{0.51, 0.58} & 0.00 \interval{0.00, 0.00}\\
\midrule
Latest code & 40.64 \interval{40.38, 40.91} & 12.23 \interval{11.63, 12.85} & 4.97 \interval{4.70, 5.24} & 33.86 \interval{33.12, 34.60}\\
Full history & 41.64 \interval{41.39, 41.89} & \textbf{10.88} \interval{10.34, 11.44} & 4.53 \interval{4.29, 4.78} & \textbf{36.11} \interval{35.42, 36.79}\\
\bottomrule
\end{tabularx}
\end{table}

With the error coefficient from Appendix~\ref{app:local} fitted separately at each layer, Fast-LeWM continues to favor a single time (Table~\ref{tab:pusherror}). In recursive LeWM some late estimates now fall one step beyond the actual split. Even with a known boundary, the inferred time depends on what the waypoint must explain.

\begin{table}[ht]
\centering
\caption{\textbf{Timing after accounting for prediction error.} We fit times on calibration scenes. Oracle miss is the share of sensitivity at fixed destination left unexplained after fitting time and coefficient for each test example. Bold compares LeWM histories.}
\label{tab:pusherror}
\paperTable{4}{1.13}\footnotesize
\begin{tabularx}{\linewidth}{@{}P{112pt}*{2}{Y}@{}}
\toprule
Interface & Calibrated steps & Oracle miss (\%)\\
\midrule
Fast-LeWM & $(21,21,21,21,21)$ & 10.93\\
\midrule
Latest code & $(5,10,15,21)$ & 4.19\\
Full history & $(5,10,16,21)$ & \textbf{3.36}\\
\bottomrule
\end{tabularx}
\end{table}

It would be risky to extrapolate even to a trial in which the pusher hits the T. We would then have to include the state of the T and deal with derivatives at impact. Nor can we exclude training on these scenes. The checkpoints differ in training and in the geometry of their features.
\end{document}